\PassOptionsToPackage{dvipsnames}{xcolor}
\documentclass[]{artificer}

\usepackage[utf8]{inputenc}
\usepackage{hyperref}
\usepackage{url}
\usepackage{booktabs}
\usepackage{amsfonts}
\usepackage{nicefrac}
\usepackage{microtype}
\usepackage{xcolor}
\usepackage{amsmath}
\usepackage{graphicx}
\usepackage{multirow}
\usepackage{pifont}
\usepackage{wrapfig}
\usepackage{algorithm}
\usepackage[noend]{algpseudocode}
\usepackage{tikz}
\usepackage{tcolorbox}
\usepackage{dsfont}
\usepackage{enumitem}
\usepackage{marvosym}
\tcbuselibrary{breakable}
\usepackage{colortbl}

\usepackage{amssymb,array,xspace,xurl}

\usepackage[T1]{fontenc}
\usepackage{xcolor}
\usepackage[most]{tcolorbox}
\usepackage{xstring}

\definecolor{pbAgentDark}{HTML}{4B3A8C}
\definecolor{pbAgent}{HTML}{7A68B8}
\definecolor{pbAgentLight}{HTML}{E9E4F5}
\definecolor{pbFrame}{HTML}{9E92C9}
\definecolor{pbInk}{HTML}{262626}
\definecolor{pbSystem}{HTML}{595959}
\definecolor{pbUser}{HTML}{8C8C8C}

\newcommand{\pbsans}{\fontfamily{Carlito-TLF}\selectfont}
\newcommand{\pbmono}{\fontfamily{zi4}\selectfont}

\makeatletter
\providecommand{\zifour@opt}{4}\providecommand{\zifour@altopt}{6}
\newif\ifpb@first
\newtcolorbox{promptbox}[1]{enhanced, breakable,
  colback=white, colframe=pbFrame, boxrule=0.6pt, arc=2.5pt, outer arc=2.5pt,
  colbacktitle=pbAgentLight, coltitle=pbAgentDark, titlerule=0pt,
  fonttitle=\pbsans\bfseries\small, toptitle=1.6pt, bottomtitle=1.4pt, lefttitle=6pt,
  title={#1},
  left=6pt, right=6pt, top=5pt, bottom=5pt, before skip=8pt, after skip=10pt,
  pad at break*=3pt,
  fontupper=\pbmono\footnotesize\color{pbInk},
  before upper={\raggedright\setlength{\parskip}{3pt plus 1pt}\pb@firsttrue}}
\newtcbox{\pb@tag}[1]{on line, enhanced, frame hidden, boxrule=0pt, arc=1.2pt, colback=#1, colupper=white,
  fontupper=\pbsans\bfseries\scriptsize, left=2.2pt, right=2.2pt, top=0.7pt, bottom=0.5pt, boxsep=0pt}
\newcommand{\prole}[1]{%
  \par\ifpb@first\pb@firstfalse\vspace*{-\parskip}\else\addvspace{3pt}\fi
  \IfBeginWith{#1}{Agent}{\def\pb@c{pbAgent}\def\pb@t{pbAgentDark}}%
    {\IfBeginWith{#1}{System}{\def\pb@c{pbSystem}}{\def\pb@c{pbUser}}\def\pb@t{pbInk}}%
  \pb@tag{\pb@c}{#1}\par\nobreak\vspace{-1pt}\color{\pb@t}}
\makeatother

\renewcommand{\pbsans}{\fontfamily{Crlt-TLF}\selectfont}
\AtBeginEnvironment{promptbox}{\tcbset{breakable/.default=false}}

\definecolor{mcBlack}{HTML}{1C1B1A}
\definecolor{mcGold}{HTML}{B88A2E}
\definecolor{figkey}{HTML}{558ED5}
\definecolor{figprog}{HTML}{76923C}
\definecolor{figreg}{HTML}{E46C0A}
\definecolor{figred}{HTML}{E8302A}
\definecolor{figgreen}{HTML}{2E9E44}
\definecolor{figgrey}{HTML}{7F7F7F}
\definecolor{figdgrey}{HTML}{595959}
\definecolor{sectiongray}{RGB}{248,248,248}
\definecolor{sectionblue}{RGB}{242,248,255}
\definecolor{unrankedgray}{gray}{0.55}

\newcommand\mypara[1]{\noindent\textbf{#1}}
\newcommand{\amind}{AMiND}

\title{Mind the Cache: Agentic KV Memory Control for World Action Models}

\author[1]{Junyan~Wang}
\author[1]{Zheyuan~Liu}
\author[1]{Bo~Miao}
\author[7]{Kangyi~Ji}
\author[1]{Qi~Chen}
\author[3]{Yang~Bai}
\author[4]{Bingzhang~Hu}
\author[5]{Xinyu~Zhang}
\author[6,7]{Feng~Zheng}
\author[1,2]{Anton~van~den~Hengel}
\author[8,{\textnormal{\Letter}}]{Dong~Gong}
\affiliation[1]{AIML, Adelaide University}
\affiliation[2]{Metacognition}
\affiliation[3]{A$^*$STAR}
\affiliation[4]{CAS}
\affiliation[5]{Monash University}
\affiliation[6]{SUSTech}
\affiliation[7]{Spatialtemporal AI}
\affiliation[8]{UNSW}
\contribution{\textsuperscript{\Letter}Corresponding author.}

\abstract{World action models (WAMs) jointly predict future video and actions. Most WAMs act from the current observation or a short history. In memory-dependent manipulation, the information that a later step depends on disappears from view before it is needed. Memory-augmented WAMs keep a memory of past frames inside the WAM and learn from demonstrations to update and reason over this memory. Agentic approaches instead assign this reasoning to an agent, which instructs a policy through language, points or bounding boxes.
However, the policy receives the past only through this instruction, from which it does not reliably recover fine visual details, such as the exact pose that an object held earlier, even when stated precisely.
To connect the reasoning and prediction of an agent directly to the execution of the WAM, we propose agentic KV memory control, in which, instead of \emph{instructing} the policy, a reasoning agent controls the memory of a WAM by writing into and manipulating its native keys and values (KV), the cache that the action expert attends to. In the proposed method, termed \amind, the agent, a vision-language model, maintains a long-term memory in text, as the task state. It decides what to remember by grounding a task schema in each episode, and when to update this memory by verifying whether a step has succeeded. Before every action chunk, the agent reasons over its long-term memory and writes a working memory for the current step into the native KV in three parts: the progress as KV encoded from text, the keyframes as the WAM's own KV of past frames, and the regions as marks on the current frame's KV. The action expert reads the working memory with its own attention, as it reads the current observation. The agent's reasoning and prediction are thus connected directly to the WAM's execution. \amind~achieves average success rates of 95.8\% on RMBench and 92.1\% on RoboTwin-MeM.
}

\metadata[Contact]{\href{mailto:junyan.wang@adelaide.edu.au}{\texttt{junyan.wang@adelaide.edu.au}},
  \href{mailto:dong.gong@unsw.edu.au}{\texttt{dong.gong@unsw.edu.au}}}
\metadata[Project Page]{\href{https://artificer-ai-lab.github.io/AMiND}{\texttt{AMiND}}}

\hypersetup{
  pdftitle={Mind the Cache: Agentic KV Memory Control for World Action Models},
  pdfauthor={Junyan Wang, Zheyuan Liu, Bo Miao, Kangyi Ji, Qi Chen, Yang Bai, Bingzhang Hu, Xinyu Zhang, Feng Zheng, Anton van den Hengel, Dong Gong}}

\begin{document}

\maketitle

\section{Introduction}
\label{sec:intro}
In memory-dependent manipulation, a robot needs to remember what it has observed and done~\cite{chen2026rmbench,dai2026robomme,yang2026eventvla}. As objects are moved or covered and earlier steps are completed, the information that a later step depends on disappears from view. For example, picking up the object that matches a hidden target requires recalling the target's appearance, and putting a moved block back requires recalling its earlier pose.
Recently, world action models (WAMs), which jointly predict future video and actions and serve as robot policies, have advanced rapidly with large-scale video and robot data~\cite{wang2026world,wu2024unleashing,zhu2025unified,wang2026unified,li2026causal}. A WAM conditions its actions on a video representation that captures the current scene and how it will evolve~\cite{hu2024video,ye2026world,yuan2026fast}. However, most WAMs build this representation from the current observation or a short history~\cite{kim2026cosmos,ni2026gigaworld,yuan2026fast,wu2024unleashing} without retaining what has disappeared from view.

\begin{figure}[t]
\centering
    \includegraphics[width=0.6\linewidth]{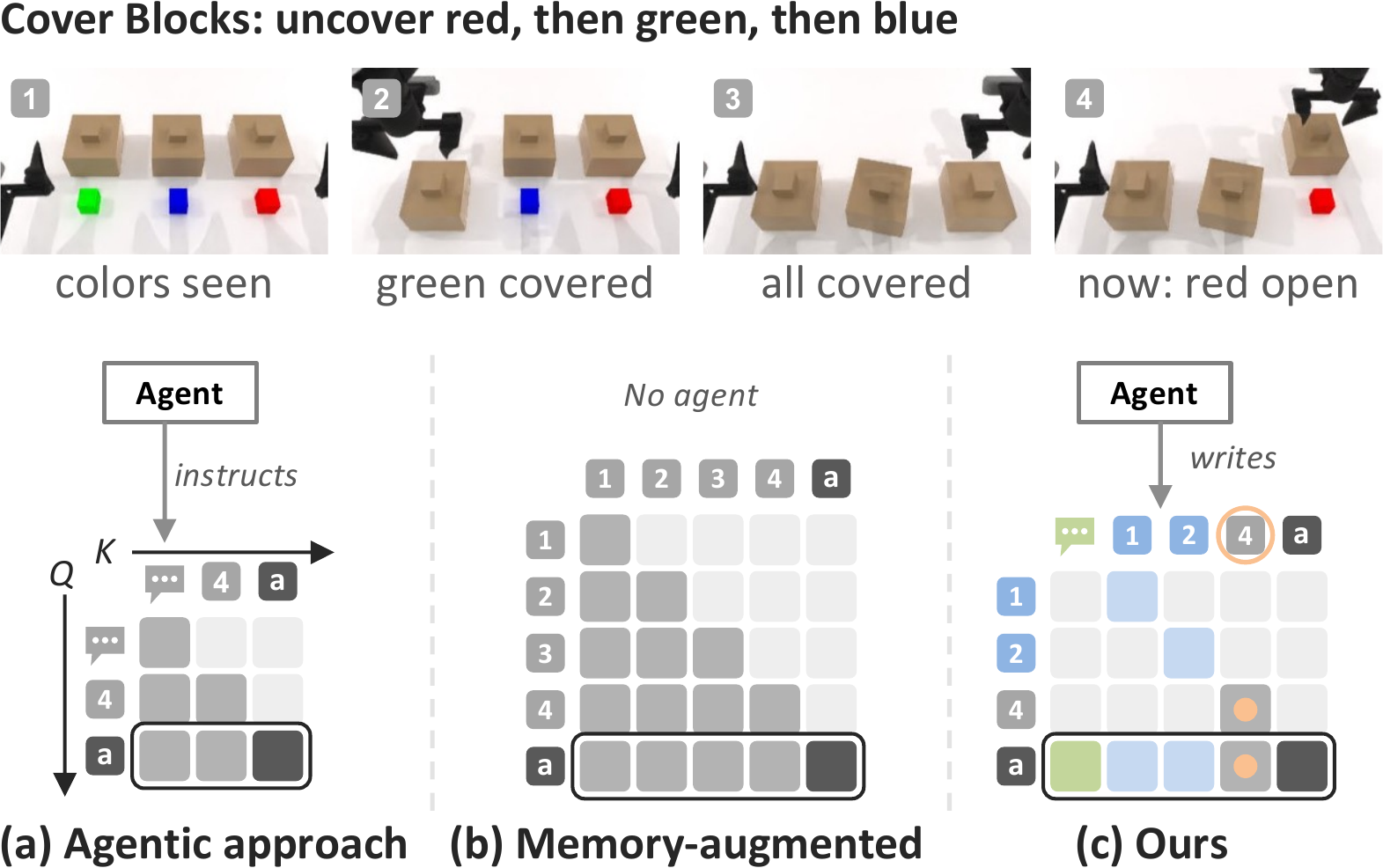}
\caption{\textbf{A Cover Blocks episode (top) and the current step's attention mask in three paradigms (bottom).} Rows are queries (Q) and columns are keys (K), as in (a), and filled cells are attended. Chips 1 to 4 are the top frames, speech bubbles are text, the dark chip \textbf{a} is the action, and the outlined row shows its attention. (a)~The agent instructs the policy through language, and the action attends to the instruction and frame~4. (b)~Each frame attends to itself and earlier frames, and the action attends to all frames. (c)~The agent writes \textcolor{figkey}{keyframes 1 and 2}, the \textcolor{figprog}{task progress} as text and a \textcolor{figreg}{region} on frame~4. Each frame attends only to itself, and the action attends to all of them.}
\label{fig:intro}
\end{figure}

As shown in Fig.~\ref{fig:intro}, memory-augmented WAMs keep a memory of past frames inside the WAM, as whole frames or compressed tokens~\cite{yang2026memorywam,wang2026dim,sun2026himem,li2026causal}. Through demonstrations, these WAMs learn to update this memory and to reason over it against the current observation, for example deciding which past frames the current step depends on and whether the previous step has succeeded.
Agentic approaches instead assign this reasoning to an agent built on a large vision-language model~\cite{jiang2026ar,sridhar2026scaling,zhang2026simple}, drawing on the rapid progress of such models in reasoning~\cite{singh2025openai,comanici2025gemini,bai2025qwen3,guo2025deepseek} and in locating objects, estimating task progress and detecting success in robotics~\cite{team2025gemini,yuan2024robopoint}. The agent keeps the past observations as its own memory and instructs the policy through language, points or bounding boxes.
The policy receives the past only through this instruction, from which it does not reliably recover fine visual details~\cite{chen2026rmbench,jiang2026ar}, for example the exact pose that an object held earlier, even when the instruction states them precisely (Fig.~\ref{fig:evidence}).
With this \emph{reasoning} over the memory assigned to an agent, the central challenge of memory-dependent manipulation is to give the policy a memory that preserves the \emph{visual evidence} of the past.

In a WAM, the memory should keep the relevant history as evidence in a form that the policy can read when it predicts actions.
In a common WAM architecture, the video expert computes keys and values (KV) from each frame, and the action expert generates actions by attending to the resulting KV cache~\cite{li2026causal,yuan2026fast}. We call this KV cache the \textbf{\emph{native KV}}.
The KV of a past frame, computed exactly as the KV of the current observation, preserves the visual evidence in the form that the action expert natively reads.
What the native KV should hold differs from scene to scene, changes as the task proceeds and depends on whether each step has succeeded.
Static strategies that manage a KV memory by fixed rules or local statistics, such as a window of recent tokens~\cite{xiao2024efficient}, cannot meet these requirements, calling for a dynamic and active strategy that maintains and reasons over the state of the task. 

We therefore let an agent that maintains and reasons over the state of the task manage the KV of the WAM, so that the memory keeps the informative parts of a long history with their fine visual details, and the agent's reasoning and prediction are connected directly to the WAM's execution. To this end, we propose \emph{agentic KV memory control} (Fig.~\ref{fig:intro}(c)), in which a reasoning agent controls the memory of the WAM by writing into and manipulating its native KV, instead of instructing the policy. We term our method \textbf{A}gentic \textbf{M}emory \textbf{i}n the \textbf{N}ative KV of the \textbf{D}iT action expert (\textbf{\amind}). 

In \amind, two designs determine what to remember, when to update the long-term memory and how to write the working memory. \textbf{(1) Agentic memory reasoning.}
The agent, a vision-language model, maintains its own long-term memory in text, as the task state. The task state works as a lookup table of the states of the episode: it records the referents and counts that the steps depend on, the progress of each step, and the times at which objects were grasped and steps were completed. The agent decides what to remember, i.e., what enters this table, by grounding a task schema in each episode. It decides when to update the table by verifying whether a step has succeeded, using its own checks of the current frame and the step events reported by a learned detector. Before every action chunk, the agent reasons over this table and the current observation, and decides how to write into and manipulate the native KV of the WAM, which holds the working memory of the current step. The working memory has three parts: the progress of the task, the keyframes that the step depends on and the regions where the step acts in the current frame. Since the table records when objects were grasped and steps were completed, the agent selects each keyframe by its time step, without reading the past frames. \amind~thus keeps two memories: the agent's long-term memory in text, over which it reasons, and the WAM's working memory in the native KV, which holds the agent's predictions.
\textbf{(2) Native KV writing.} Instead of passing these outputs and predictions to the policy as an instruction, the agent writes each part of the working memory into the native KV in its own form: the progress as KV encoded from the text, the keyframes as the WAM's own KV of the past frames, and the regions as marks on the current frame's KV. The native KV of each chunk thus holds three groups of keys and values, from the current frame with its region marks, from the keyframes and from the progress. By rewriting the native KV before every action chunk, the agent acts directly on the memory of the WAM. The native KV thus preserves the visual evidence of the past, and the action expert reads the working memory in the same way as the current observation.
In our implementation, we keep the agent and the video expert frozen and fine-tune the action expert with the WAM's own objective to read the working memory. 

In summary, we introduce agentic KV memory control, a paradigm that lets a reasoning agent control the memory of a WAM by writing into and manipulating the native KV that the action expert reads with its own attention. In this paradigm, the agent maintains a long-term memory of the task in text and writes a working memory into the native KV before every action chunk to control the memory of the WAM, so the native KV takes the place of the instruction as the interface between the agent and the WAM. \amind~realizes this paradigm with agentic memory reasoning and native KV writing, and achieves average success rates of 95.8\% on RMBench and 92.1\% on RoboTwin-MeM.

\section{Related Work}
\label{sec:related_work}

\mypara{Robotic manipulation.}
Learning-based robotic manipulation trains a visuomotor policy that maps camera images and the robot's proprioceptive state to actions~\cite{levine2016end,kalashnikov2018scalable,mandlekar2021matters,zhao2023learning,chi2025diffusion}. Vision-language-action models (VLAs) build a policy on a pretrained vision-language model to inherit Internet-scale knowledge~\cite{brohan2023rt,kim2024openvla,black2024pi_0,intelligence2025pi_}.
Memory-dependent manipulation extends this setting to tasks whose correct action depends on what the robot observed and did earlier~\cite{fang2025sam2act,cherepanov2026memory,chen2026rmbench,dai2026robomme,yang2026eventvla}. 
Among memory-augmented policies, MemoryVLA~\cite{shi2026memoryvla} attends to a memory bank of past features, and EventVLA~\cite{yang2026eventvla} learns to select the frames of task-critical events as keyframes.
SimpleMemVLA~\cite{yin2026simplememvla} feeds a window of recent video to its vision-language backbone and leaves the
selection of evidence to attention.
BridgeVLA++~\cite{li2026bridgevla++} takes a 3D point cloud from RGB-D cameras and attends to stored features of selected keyframes. These methods keep the memory inside the policy and learn its use from demonstrations, while \amind~is a WAM that takes 2D images, and a reasoning  agent controls its memory.

\mypara{World action models.}
World action models (WAMs) extend the visuomotor policy with a model of how the scene evolves, predicting future video together with actions~\cite{wang2026world,wu2024unleashing,zhu2025unified,kim2026cosmos,ye2026world,yuan2026fast}. 
Memory-augmented WAMs condition their predictions on the episode history~\cite{li2026causal,yang2026memorywam,wang2026dim,sun2026himem,zhao2026memory}. LingBot-VA~\cite{li2026causal} caches the KV of past video and action tokens, MemoryWAM~\cite{yang2026memorywam} keeps anchor frames at event boundaries and compresses the long-range history into gist tokens, and
HiMem-WAM~\cite{sun2026himem} learns a gate that writes compact task states at predicted skill transitions. 
In our method, a reasoning agent decides what the native KV holds and when it changes, and writes a working memory into the native KV before each action chunk. 
The action expert reads this working memory with its own attention, in the same way as it reads the current observation.

\mypara{Agentic robot control.}
Language agents interleave reasoning with actions~\cite{yao2022react} and maintain a memory of past experience to guide later decisions~\cite{shinn2023reflexion,park2023generative,packer2023memgpt,xu2026mem}.  Agentic approaches to memory-dependent manipulation assign the reasoning to such an agent, which keeps the past observations as its memory and instructs a policy that acts from the current observation~\cite{sridhar2026scaling,jiang2026ar}. 
Mem-0~\cite{chen2026rmbench} fine-tunes a planning module to issue subtasks and a classifier to detect when each subtask ends, MemER~\cite{sridhar2026scaling} fine-tunes a vision-language model to select keyframes and issue subtasks in language, and AR-WAM~\cite{jiang2026ar} replaces language instructions with a target bounding box and an operation token. BPP~\cite{mark2026bpp} prompts a vision-language model to detect the keyframes of task-specific events and conditions the policy on all detected keyframes. In our method, the agent acts on the native KV instead of instructing the policy: it selects the keyframes that the current step depends on and writes these keyframes as the WAM's own KV of the past frames.

\begin{figure*}[t]
\centering
    \includegraphics[width=0.95\linewidth]{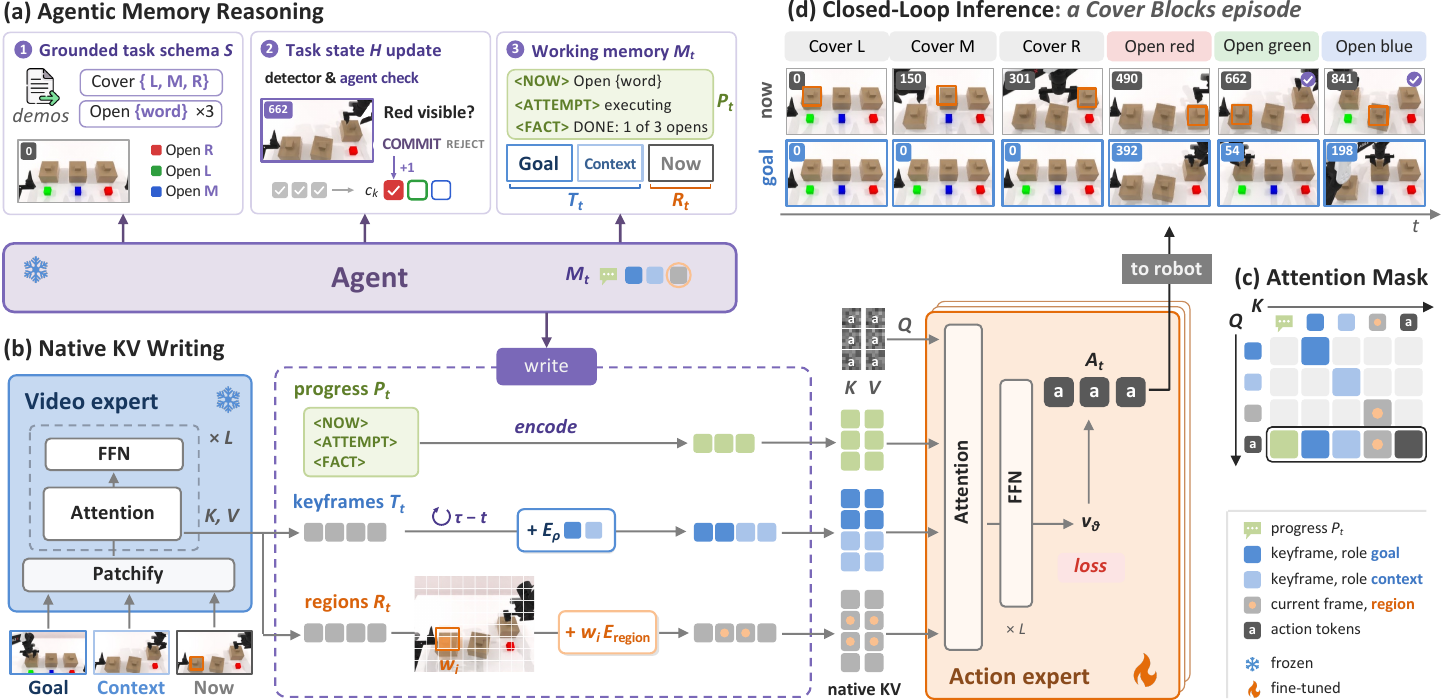}
\caption{\textbf{Overview of \amind.} (a)~In agentic memory reasoning, the agent induces the task schema from the demonstrations, grounds it in every episode, updates the task state from the detector and its own checks, and composes the working memory of \textcolor{figprog}{progress}, \textcolor{figkey}{keyframes} and \textcolor{figreg}{regions}. (b)~In native KV writing, the agent writes the working memory into the native KV, which the action expert reads to denoise the action chunk. (c)~In the attention mask, each frame attends only to itself, and the action tokens attend to all tokens. (d)~In closed-loop inference on Cover Blocks, the row \textit{now} shows the current frame and its \textcolor{figreg}{region} at each step, and the row \textit{goal} shows the \textcolor{figkey}{goal frame} written for that step.}
\label{fig:overview}
\end{figure*}

\section{\amind}
\label{sec:method}

\subsection{Preliminaries and Overview}
\label{subsec:overview}

\mypara{Preliminaries.} At a time step $t$, a policy receives an observation $o_t$, consisting of camera images and the robot's proprioceptive state, together with a language instruction $l$, and predicts an action chunk $A_t$ of the next $h$ actions. In a memory-dependent task, the same $o_t$ and $l$ may call for different action chunks, depending on information that was observed earlier and is no longer visible. The policy therefore needs a memory $M_t$ of this information.

A world action model (WAM) is a visuomotor policy $\pi(A_t\mid o_t,l)$ extended with a model of how the scene will evolve. We build on Fast-WAM~\cite{yuan2026fast}, which follows a common architecture of WAMs: a video expert, initialized from a pretrained video diffusion model, and an action expert form a mixture-of-transformers~\cite{liang2024mixture}. The two experts are diffusion transformers (DiTs) with separate weights, trained with a flow-matching loss to predict future
video latents together with the action chunk. At test time, Fast-WAM generates only the action chunk, not the future video, and its video expert encodes only the current observation. In every layer, the action tokens attend to the video tokens of $o_t$. This attention~\cite{vaswani2017attention} projects the tokens of an input $x$ to keys $K$ and values $V$, and queries $Q$ attend to them by
\begin{equation}
  \mathrm{Attn}\big(Q,\mathrm{KV}(x)\big)=\mathrm{softmax}\big(QK^{\top}/\sqrt{d}\,\big)\,V,
  \label{eq:kv}
\end{equation}
where $\mathrm{KV}(x)=(K,V)$ and $d$ is the key dimension. The tokens of $o_t$ attend only to one another,
so the video expert computes $\mathrm{KV}(o_t)$ once, and the action expert denoises the action chunk by reading this cached $\mathrm{KV}(o_t)$~\cite{kwon2023efficient} at every denoising step as in Eq.~\eqref{eq:kv}:
\begin{equation}
  A_t\sim\pi\big(\,\cdot\mid \mathrm{KV}(o_t),\, l\,\big).
  \label{eq:wam}
\end{equation}
We refer to the keys and values in this KV cache as the \textbf{\emph{native KV}} of the action expert, since the action expert reads the observation through these keys and values. The native KV thus determines the visual input on which the WAM acts: the action expert generates every action chunk by attending to it, so visual information outside the native KV does not reach the action expert. In Fast-WAM, the native KV holds only the current observation, so the action expert cannot use the history before $o_t$. Some WAMs, such as LingBot-VA~\cite{li2026causal}, also cache the KV of past frames, so the native KV can hold the past in the form that the action expert reads.

\mypara{Overview.} The policy in Eq.~\eqref{eq:wam} conditions each action chunk on the current observation alone.
In \amind, an agent maintains the task state $\mathcal{H}_t$, a long-term memory in text, throughout the episode. Before every action chunk, the agent reasons over the task state and the current observation $o_t$ to compose a working memory $M_t$ for the current step, and writes $M_t$ into the native KV of this policy:
\begin{equation}
  \begin{gathered}
    M_t=f_{\mathrm{reason}}\big(\mathcal{H}_t,\,o_t,\,l\big),\qquad
    \mathcal{C}_t=f_{\mathrm{write}}\big(M_t,\,o_{\le t}\big),\\
    A_t\sim\pi\big(\cdot\mid\mathcal{C}_t,\,l\big),
  \end{gathered}
  \label{eq:framework}
\end{equation}
where $\mathcal{C}_t$ is the native KV that the action expert attends to. The task state is a text record of states, such as the progress of each step and its referents, rather than of past observations, and the agent updates it only at verified events. The past observations $o_{<t}$ are kept as observed, and the task state refers to a past frame by its time step. With $\mathcal{C}_t=\mathrm{KV}(o_t)$, Eq.~\eqref{eq:framework} reduces to Eq.~\eqref{eq:wam}. From another perspective, Eq.~\eqref{eq:framework} makes the native KV the interface between the agent and the WAM: the agent keeps the instruction $l$ unchanged and sets the input of the WAM for every action chunk by writing $\mathcal{C}_t$. Fig.~\ref{fig:overview} illustrates our method.
(1)~In \textbf{agentic memory reasoning} $f_{\mathrm{reason}}$ (Sec.~\ref{subsec:control}), the agent, a vision-language model, induces a task schema once from the demonstrations and grounds it in each episode to decide what the task state keeps. It updates the task state only after it verifies a step from the events of a detector, which reads the robot's recent trajectory and $\mathrm{KV}(o_t)$, and from its own checks of the current frame. It composes the working memory $M_t=(\mathcal{P}_t,\mathcal{T}_t,\mathcal{R}_t)$.
(2)~In \textbf{native KV writing} $f_{\mathrm{write}}$ (Sec.~\ref{subsec:write}), the agent writes the progress $\mathcal{P}_t$ as keys and values encoded from text, the keyframes $\mathcal{T}_t$ as the WAM's own $\mathrm{KV}(o_\tau)$, which preserve the visual evidence of the past frames, and the regions $\mathcal{R}_t$ as marks on $\mathrm{KV}(o_t)$. The attention in Eq.~\eqref{eq:kv} treats every key and value alike, so the action expert reads this memory in the same way as the current observation. \textbf{Fine-tuning} (Sec.~\ref{subsec:finetune}) trains the action expert and the role and region embeddings with the flow-matching loss of the WAM, and we train a detector for each task separately. In closed-loop inference, the agent and the WAM repeat Eq.~\eqref{eq:framework} for every action chunk on observations alone.

\subsection{Agentic Memory Reasoning}
\label{subsec:control}

This subsection defines $f_{\mathrm{reason}}$ in Eq.~\eqref{eq:framework}: the agent carries out the reasoning that memory-augmented WAMs learn from demonstrations. It decides what its long-term memory, the task state, keeps and when to update it, and composes the working memory from it before each action chunk.

\mypara{Grounded task schema.}
To decide what to remember, the agent relies on a schema $\mathcal{S}$ of the task, which separates the steps that all episodes share from what the agent determines in each episode. The schema thus tells the agent which details, such as a target or a count, the long-term memory must keep. The agent induces $\mathcal{S}$ once per task from the step-by-step descriptions that accompany the demonstrations, which also give the progress in fine-tuning. A step repeated in a row becomes one step with a repetition count. What differs across demonstrations becomes a placeholder, \texttt{\{word\}} for a word, e.g.,
\textit{Move the block back to the} \texttt{\{word\}} \textit{mat}, and \texttt{\{count\}} for a count:
\begin{center}
  \small
  $\mathcal{S}$:\quad Step~1 \texttt{\{word\}} $\rightarrow$ Step~2 $\times$ \texttt{\{count\}} $\rightarrow$ $\cdots$
  $\rightarrow$ Step~$N$.
\end{center}
The agent grounds $\mathcal{S}$ in every episode: it reads each \texttt{\{count\}} from the first frame and resolves each \texttt{\{word\}} and each referring expression to its referent the first time a step needs it. To ground a referent, the agent answers a question about the scene or chooses among numbered objects in a frame. The grounded schema thus defines the agent's task state, which works as a lookup table of states: each referent and the progress of each step. The instruction $l$ in Eq.~\eqref{eq:wam} stays the
same over an episode, while the task state changes as the steps succeed, so the task state, not $l$, tells which step comes next.

\mypara{Task state update.}
To decide when to update the task state, the agent relies on events that report a step's success, since executing an action chunk does not guarantee that the step takes effect. Events come from (1) a detector trained for the task, which reads the robot's recent trajectory and $\mathrm{KV}(o_t)$, and (2) the agent itself, which checks the current frame when the gripper grasps and then releases an object but the detector reports no event. The detector thus lets the agent revisit the task state only when a step may have ended. The agent answers each event of step $k$ with $y\in\{\texttt{COMMIT},\texttt{REJECT}\}$ and counts the committed events in $c_k$:
\begin{equation}
  c_k \leftarrow c_k + \mathds{1}(y=\texttt{COMMIT}).
  \label{eq:state}
\end{equation}
On \texttt{COMMIT}, step $k$ is complete once $c_k$ reaches its repetition count, either one or the grounded \texttt{\{count\}}. On \texttt{REJECT}, the action expert repeats step $k$, which the progress still names. The agent chooses $y$ by weighing the detector's confidence and its own checks against the cost of a wrong answer, e.g., a wrong \texttt{COMMIT} skips a press, and a wrong \texttt{REJECT} repeats one. When the robot comes to rest after step $k$, the agent hands step $k{+}1$ to the action expert by naming it in the progress.
The agent records this time step in the task state, together with the time steps at which a gripper closes. These time steps link each completed step and each grasp to the frame that shows it, so that the agent can later select this frame as a keyframe without reading the past frames.

\mypara{Working memory composition.}
Before each action chunk, the agent reasons over the task state and the current observation, predicts which past frames the current step depends on, and composes the working memory $M_t=(\mathcal{P}_t,\mathcal{T}_t,\mathcal{R}_t)$ of the current step. The three parts hold what the current step needs:
\begin{itemize}[leftmargin=*,nosep]
  \item The progress $\mathcal{P}_t$ is text that states the current step, its execution status, and the last completed
  step or the count $c_k$. The step text keeps each \texttt{\{word\}} unfilled, so the referents reach the action expert through the keyframes and regions.
  \item The keyframes $\mathcal{T}_t$ are past frames with one of two roles: a goal frame that shows the past state the current step depends on, which the agent selects by reasoning over the recorded time steps, and context frames that show how far the step has gone, namely the frames of the last pick-up or put-down and of one chunk ago.
  \item The regions $\mathcal{R}_t$ mark the grounded referents in the current head and wrist views and show where the
  step acts.
\end{itemize}
The observation $o_t$ cannot show which step comes next, how the scene looked before or which of several similar objects a step refers to. The progress, the keyframes and the regions supply this information, in that order. The size of $M_t$ is independent of the episode length. With $M_t$, the policy in Eq.~\eqref{eq:wam} becomes
\begin{equation}
  A_t\sim\pi\big(\,\cdot\mid \mathrm{KV}(o_t),\, M_t,\, l\,\big).
  \label{eq:memory}
\end{equation}
The agent then realizes the conditioning on $M_t$ in Eq.~\eqref{eq:memory} by writing $M_t$ into the native KV of the action expert.

\subsection{Native KV Writing}
\label{subsec:write}

The three parts of $M_t$ are text, past frames and locations in the current frame. The agent therefore writes each part in its own form, as shown in Fig.~\ref{fig:overview}(b), so that each part keeps its information in a form that the action expert reads. This defines $f_{\mathrm{write}}$ in Eq.~\eqref{eq:framework}.

\mypara{Writing the progress.}
The progress $\mathcal{P}_t$ consists of three textual fields: 
(1)~\texttt{<NOW>}, the step handed to the action expert, or a hold command when no step is handed over; 
(2)~\texttt{<ATTEMPT>}, its execution status (executing or waiting for the next step); 
(3)~\texttt{<FACT>}, the last completed step or, within a repeated step, its committed count $c_k$, e.g., \textit{DONE: 2 of 3 left presses}. 
The agent's vision-language model encodes each field into a feature vector. A fixed transform maps this vector to the keys and values $\mathrm{KV}(\mathcal{P}_t)$ of every layer: a random orthogonal projection followed by a rescaling to the mean norm of the WAM's own keys and values. The transform is not fine-tuned, so the keys and values of a field depend only on its text. The three fields occupy 8, 4 and 2 tokens per layer, respectively. The action expert reads $\mathrm{KV}(\mathcal{P}_t)$ only in the early denoising steps, which determine the coarse structure of the action chunk~\cite{li2023gligen}.

\mypara{Writing the keyframes.}
The agent names each keyframe in $\mathcal{T}_t$ by its time step and its role, goal or context.
For each keyframe $o_\tau\in\mathcal{T}_t$, observed at time step $\tau<t$, the video expert computes the WAM's own keys and values $\mathrm{KV}(o_\tau)$ exactly as it computes $\mathrm{KV}(o_t)$. To let the action expert distinguish a keyframe from the current frame and recognize its role, the agent places each keyframe at its time of observation and adds a role embedding:
\begin{equation}
  \mathrm{KV}(o_\tau;\rho)=\mathrm{KV}_{\tau-t}(o_\tau)+E_\rho,
  \label{eq:keyframe}
\end{equation}
where $\mathrm{KV}_{\tau-t}$ places the keyframe at temporal position $\tau-t$ relative to the current frame, $\rho\in\{\mathrm{goal},\mathrm{context}\}$ is the role of $o_\tau$, and $E_\rho$ is the learned embedding of this role, added to the keys and the values of the keyframe. With rotary position embeddings~\cite{su2024roformer}, this placement only rotates the cached keys. Since each frame attends only to itself (Fig.~\ref{fig:overview}(c)), its keys and values do not depend on the other frames, so the KV of each keyframe is computed once.

\mypara{Writing the regions.}
The agent grounds a referent with a discrete answer, such as a number, a color or a side, that identifies one of a few candidates. Each candidate is either a fixed place of the task layout or an object in the head view, whose image point is back-projected onto the table. The referent's position is projected into the head and wrist views of the current frame $o_t$ with the camera parameters, and the regions $\mathcal{R}_t$ are squares around the projections. The agent thus only chooses the candidate, and the camera geometry gives the center of each square, whose size is fixed. Since the wrist views move with the arm, the projection is repeated for every action chunk.

To let the action expert locate the referents, the agent adds a learned region embedding $E_{\mathrm{region}}$ to the keys and values of $o_t$, weighted by each token's overlap with $\mathcal{R}_t$:
\begin{equation}
  \mathrm{KV}(o_t^i;\mathcal{R}_t)=\mathrm{KV}(o_t^i)+w_i\,E_{\mathrm{region}},
  \label{eq:region}
\end{equation}
where $o_t^i$ is the $i$-th token of $o_t$ and $w_i$ is the fraction of its image patch inside $\mathcal{R}_t$, normalized to a maximum of one per view. A region adds no keys or values: it marks the current frame's keys and values that cover the referent.

With all three parts written, the native KV $\mathcal{C}_t=f_{\mathrm{write}}(M_t,o_{\le t})$ of the action expert holds three groups of keys and values: those of the current frame marked by the regions, $\mathrm{KV}(o_t;\mathcal{R}_t)$, and those of the keyframes, $\mathrm{KV}(\mathcal{T}_t)$, at every denoising step, and those of the progress, $\mathrm{KV}(\mathcal{P}_t)$, in the early steps. Eq.~\eqref{eq:memory} then becomes
\begin{equation}
  A_t\sim\pi\big(\,\cdot\mid \mathrm{KV}(o_t;\mathcal{R}_t),\,\mathrm{KV}(\mathcal{P}_t),\,
  \mathrm{KV}(\mathcal{T}_t),\, l\,\big).
  \label{eq:written}
\end{equation}
Only the keys and values in Eq.~\eqref{eq:wam} change, so the action expert reads the working memory with its own attention.

\subsection{Training and Inference}
\label{subsec:finetune}

\mypara{Fine-tuning.}
The pretrained action expert has read only the current observation and is therefore fine-tuned on the demonstrations of each task to read the native KV as the agent writes it. At each time step $t$ of a demonstration, the progress $\mathcal{P}_t$ comes from the step-by-step descriptions, the agent names the keyframes $\mathcal{T}_t$, and the regions $\mathcal{R}_t$ lie around the demonstration's referents.
In our implementation, we keep the agent and the video expert frozen and train the action expert, together with the role and region embeddings, to read the native KV for each task.

The action expert is trained with the flow-matching loss of the WAM. The chunk is noised to $A_t^\sigma=(1-\sigma)A_t+\sigma\epsilon$ with $\epsilon\sim\mathcal{N}(0,I)$ at a noise level $\sigma\in[0,1]$, and the action expert predicts its velocity from the native KV:
\begin{equation}
  \begin{gathered}
    v_t = v_\theta\big(A_t^\sigma,\sigma\mid \mathrm{KV}(o_t;\mathcal{R}_t),\,\mathrm{KV}(\mathcal{P}_t),\,
    \mathrm{KV}(\mathcal{T}_t),\, l\big),\\
    \mathcal{L}(\theta) = \mathbb{E}_{t,\sigma,\epsilon}\,\big\|\,v_t-(\epsilon-A_t)\,\big\|^2,
  \end{gathered}
  \label{eq:loss}
\end{equation}
where $\theta$ denotes the parameters of the action expert and of the embeddings $E_\rho$ and $E_{\mathrm{region}}$. The detector of each task is a multilayer perceptron that predicts, from the robot's recent trajectory and the pooled $\mathrm{KV}(o_t)$, whether a step takes effect at time step $t$. The detector is trained separately on rollouts of the fine-tuned WAM in development scenes, with the effects recorded by the simulator as training labels, so that it also sees the WAM's failed attempts.

\mypara{Closed-loop inference.}
At test time, the agent and the WAM run on observations alone. The agent runs asynchronously with the robot~\cite{sridhar2026scaling}. While the robot executes a chunk, the agent composes the working memory of the next chunk. At an event, the agent updates the task state and composes the working memory again. Since the task state changes only at events, the robot starts most chunks without waiting for the agent and waits only while the agent answers an event. The agent writes the working memory into the native KV before the next chunk. The action expert denoises the chunk from the native KV, and the robot executes it.

\section{Experiments}
\label{sec:experiment}

\begin{table*}[t]
\caption{\textbf{Comparison with manipulation methods on RMBench~\cite{chen2026rmbench}.}
We report success rates (\%). Our results follow the standard evaluation protocol of RMBench, and the other results are those reported in prior work.
M$(1)$ tasks (Observe, Rearrange, Put Back, Swap Blocks and Swap T) require a single past observation to disambiguate the current state, and M$(n)$ tasks (Battery, Ranking, Cover and Press) require two or more past observations or event records.}
\label{tab:rmbench}
\centering
\setlength{\tabcolsep}{3.8pt}
\resizebox{\textwidth}{!}{%
\begin{tabular}{l*{10}{>{\centering\arraybackslash}m{4.8em}}}
\toprule
\multicolumn{1}{c}{Method} & \textbf{Avg.} & Observe & Rearrange & Put Back & Swap Blocks & Swap T & Battery & Ranking & Cover & Press \\
\midrule
\rowcolor{sectiongray}
\multicolumn{11}{c}{\textit{Agentic Approaches}} \\
\midrule
MemER~\cite{sridhar2026scaling} & 8.7 & 7 & 17 & 0 & 14 & 7 & 27 & 0 & 6 & 0 \\
Mem-0~\cite{chen2026rmbench} & 42.0 & 4 & 89 & 90 & 67 & 14 & 28 & 18 & 68 & 0 \\
AR-WAM~\cite{jiang2026ar} & 67.8 & 84 & 86 & 88 & 82 & 16 & 52 & 34 & 78 & 90 \\
Orchestra~\cite{wen2026let} & 68.2 & 81 & 95 & 81 & 86 & 10 & 30 & 65 & 69 & 97 \\
RoboHarness~\cite{huang2026roboharness} & 77.2 & 90 & 85 & 100 & 95 & 15 & 50 & 80 & 80 & 100 \\
\midrule
\rowcolor{sectiongray}
\multicolumn{11}{c}{\textit{Memory-Augmented Policies}} \\
\midrule
CondenseVLA~\cite{hong2026condensevla} & 21.6 & 12 & 39 & 46 & 35 & 12 & 15 & 13 & 22 & 0 \\
MemoryVLA~\cite{shi2026memoryvla} & 41.8 & 2 & 53 & 81 & 76 & 9 & 33 & 53 & 69 & 0 \\
Mem4Act~\cite{zhang2026mem4act} & 61.0 & 22 & 99 & 100 & 100 & 63 & 29 & 26 & 100 & 10 \\
ReCAT~\cite{vanjani2026recat} & 62.4 & 4 & 96 & 100 & 100 & 64 & 43 & 99 & 50 & 6 \\
EventVLA~\cite{yang2026eventvla} & 67.9 & 21 & 96 & 95 & 96 & 87 & 35 & 81 & 97 & 3 \\
IMPRINT~\cite{wu2026memory} & 72.8 & 6 & 99 & 100 & 100 & 100 & 35 & 84 & 100 & 31 \\
EvoMem-VLA~\cite{na2026evomem} & 80.7 & 28 & 100 & 92 & 100 & 100 & 44 & 96 & 96 & 70 \\
SimpleMemVLA~\cite{yin2026simplememvla} & 94.0 & 65 & 100 & 100 & 100 & 93 & 90 & 100 & 98 & 100 \\
\midrule
\rowcolor{sectiongray}
\multicolumn{11}{c}{\textit{World Action Models}} \\
\midrule
Fast-WAM~\cite{yuan2026fast} & 5.9 & 0 & 0 & 0 & 0 & 7 & 20 & 26 & 0 & 0 \\
HiMem-WAM~\cite{sun2026himem} & 26.3 & 28 & 33 & 32 & 38 & 27 & 28 & 24 & 19 & 8 \\
RM-WAM~\cite{miao2026rm} & 55.8 & 27 & 65 & 70 & 62 & 58 & 30 & 75 & 64 & 51 \\
DiM-WAM~\cite{wang2026dim} & 69.8 & 13 & 99 & 98 & 96 & 97 & 48 & 87 & 56 & 34 \\
LingBot-VA~\cite{li2026causal} & 78.2 & 13 & 100 & 100 & 99 & 88 & 41 & 100 & 79 & 84 \\
MemoryWAM~\cite{yang2026memorywam} & 83.0 & 27 & 100 & 100 & 100 & 94 & 41 & 100 & 98 & 87 \\
MaP-WAM~\cite{zhao2026memory} & 83.3 & 19 & 66 & 100 & 97 & 96 & 82 & 94 & 100 & 96 \\
\midrule
\rowcolor{sectionblue}
\textbf{\amind~(Ours)} & \textbf{95.8} & 88 & 98 & 100 & 99 & 93 & 99 & 95 & 90 & 100 \\
\bottomrule
\end{tabular}}
\end{table*}

\subsection{Implementation Details}
\label{subsec:impl}

\mypara{Model configuration.}
\amind~is built on Fast-WAM~\cite{yuan2026fast}, and the WAM is initialized from the released Fast-WAM checkpoint, which was trained on RoboTwin~2.0~\cite{chen2025robotwin}. The video expert is the 5B DiT of Wan2.2-TI2V-5B~\cite{wan2025wan}, and the action expert is a 1B DiT of width 1024 with the same 30 layers as the video expert. The head and two wrist images are tiled into one $384\times320$ frame, which the video expert processes as 120
tokens. An action chunk holds $h=32$ actions, each setting six joint positions and one gripper opening per arm.
The agent is a frozen Qwen3.8-27B~\cite{qwen38} in BF16 with greedy decoding and thinking disabled at run time. We disable thinking mainly to keep the latency low: the agent still draws on the capability of the vision-language model to maintain and reason over its task state, but it answers each call directly with a prediction, such as a referent, a time step or \texttt{COMMIT}, instead of spending time on a long chain of reasoning or planning, so that it stays tightly coupled with the WAM at the granularity of single action chunks (Sec.~\ref{supp:time}). The agent induces the schema of each task once, before evaluation, with thinking enabled. Besides the current frame, the action expert attends to at most three keyframes per chunk, one goal frame and two context frames. Each role or region embedding has one learned vector per layer for the keys and one for the values, initialized to zero. The region squares are about 32 pixels wide in the head view. Each detector is a multilayer perceptron with hidden widths 128 and 64 that reads the robot's trajectory over the last 16 time steps and the pooled $\mathrm{KV}(o_t)$ at the 11th layer.

\mypara{Training and inference settings.}
For each task, we fine-tune the action expert with the loss in Eq.~\eqref{eq:loss} on four 80GB A100 GPUs, using AdamW with a learning rate of $10^{-4}$ and cosine decay and keeping the video expert frozen. Each model is fine-tuned for more than 30k updates. Training uses 45 of the 50 demonstrations of each task, with additional scripted episodes, and keeps 5 for validation. Each detector is trained on 35 to 97 rollouts in development scenes, where the simulator updates the task state in place of the agent. All training and development scenes are disjoint from the 100 evaluation
scenes of each task. At test time, our method runs on observations alone, and the WAM denoises each chunk in 10 steps, with the progress read in the first 6, as in fine-tuning. The robot executes 24 of the 32 actions, and vLLM~\cite{kwon2023efficient} serves the agent.
Following the standard evaluation protocol, each task is evaluated once on the first 100 seeds starting from 100000 that the expert completes.

\begin{table*}[t]
\caption{\textbf{Comparison with manipulation methods on RoboTwin-MeM~\cite{yang2026eventvla}.}
We report success rates (\%). Our results follow the standard evaluation protocol of RoboTwin-MeM, and the other results are those reported in prior work. The eight tasks require the robot to remember one to five intermediate observations.}
\label{tab:robotwin_mem}
\centering
\setlength{\tabcolsep}{4pt}
\resizebox{\textwidth}{!}{%
\begin{tabular}{l*{9}{>{\centering\arraybackslash}m{4.8em}}}
\toprule
\multicolumn{1}{c}{Method} & \textbf{Avg.} & Rearrange Hard & Put Back Hard & Pick in Order & Pick Unhidden & Cover Hard & Find Seal & Reproduce Route & Press Keyframe \\
\midrule
Mem-0~\cite{chen2026rmbench} & 0.0 & 0 & 0 & 0 & 0 & 0 & 0 & 0 & 0 \\
StarVLA-OFT~\cite{community2026starvla} & 3.8 & 3 & 26 & 0 & 0 & 0 & 0 & 0 & 1 \\
$\pi_{0.5}$~\cite{intelligence2025pi_} & 7.8 & 20 & 19 & 1 & 14 & 0 & 8 & 0 & 0 \\
MemER~\cite{sridhar2026scaling} & 10.5 & 32 & 4 & 12 & 2 & 0 & 26 & 3 & 5 \\
MemoryVLA~\cite{shi2026memoryvla} & 10.8 & 39 & 0 & 1 & 9 & 1 & 11 & 0 & 25 \\
EventVLA~\cite{yang2026eventvla} & 75.3 & 62 & 93 & 90 & 54 & 94 & 63 & 98 & 48 \\
\midrule
\rowcolor{sectionblue}
\textbf{\amind~(Ours)} & \textbf{92.1} & 97 & 90 & 92 & 99 & 94 & 70 & 95 & 100 \\
\bottomrule
\end{tabular}}
\end{table*}

\subsection{Simulation Experiments}
\label{subsec:sim}

We evaluate \amind~in simulation on two memory-dependent manipulation benchmarks, RMBench~\cite{chen2026rmbench} and RoboTwin-MeM~\cite{yang2026eventvla}.

\mypara{RMBench.}
RMBench~\cite{chen2026rmbench} contains nine memory-dependent manipulation tasks built on RoboTwin~2.0~\cite{chen2025robotwin}. Each task provides 50 demonstrations with step-by-step descriptions and is evaluated over 100 episodes. In Table~\ref{tab:rmbench}, memory-augmented policies and WAMs learn their memory from the demonstrations, and agentic approaches pass the conclusions of an agent to the policy as language, points or bounding boxes. On Observe, which
requires identifying the object that matches a hidden target, three agentic approaches exceed SimpleMemVLA~\cite{yin2026simplememvla}, which has the highest success rate among these policies and WAMs. On Swap T, which requires the exact initial poses of the blocks, six of these policies and WAMs exceed 90\%, and no agentic approach exceeds 16\%. In \amind, a reasoning agent controls the memory of the WAM. The agent carries out the reasoning that Observe requires, and the native KV preserves the visual evidence that Swap T requires. Our method thus achieves at least 88\% on all nine tasks, including Observe and Swap T, and the highest average
success rate in Table~\ref{tab:rmbench}, 95.8\%, while every other method falls to 65\% or below on at least one task.

\begin{figure}[t]
\centering
\begin{minipage}[t]{0.485\textwidth}
\vspace{0pt}
\centering
    \includegraphics[width=\linewidth]{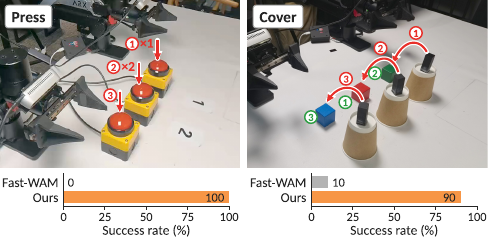}
 \caption{\textbf{Real-world experiments on an ARX dual-arm robot.} The top row shows the Press (left) and Cover
  (right) setups, and the bottom row the success rates over 20 trials per task. In Press, the
  \textcolor{figred}{arrows} mark the button presses in order, and $\times$1 and $\times$2 are the press counts on the
  cards. In Cover, the \textcolor{figred}{arrows} move the cups onto the blocks in order, and the
  \textcolor{figgreen}{numbers} beside the blocks give the lifting order. The bars compare Fast-WAM~\cite{yuan2026fast} and
  \amind.}
\label{fig:real}
\end{minipage}\hfill
\begin{minipage}[t]{0.485\textwidth}
\vspace{0pt}
\centering
    \includegraphics[width=0.98\linewidth]{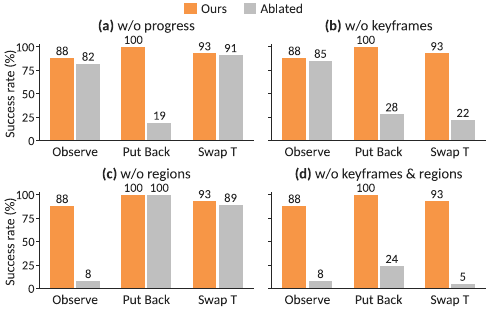}
\caption{\textbf{Ablation study on three RMBench~\cite{chen2026rmbench} tasks.} Success rates are over 100 episodes per task.
Each panel compares \amind~with one ablated variant without (a)~the progress, (b)~keyframes,
  (c)~regions, or (d)~keyframes and regions.}
\label{fig:ablation}
\end{minipage}
\end{figure}

\mypara{RoboTwin-MeM.}
RoboTwin-MeM~\cite{yang2026eventvla} extends RMBench-style tasks so that the evidence for a later step appears during execution and becomes unobservable afterwards. Each of the eight tasks provides 50 demonstrations, and we evaluate over 100 episodes. Among the methods in Table~\ref{tab:robotwin_mem}, EventVLA learns
to select the frames of task-critical events as keyframes. In \amind, the agent decides which past observations the current step depends on and writes them as keyframes into the native KV, preserving their visual evidence. \amind~achieves an average success rate of 92.1\%, 16.8 points above EventVLA.

\subsection{Real-World Experiments}
\label{subsec:real}

We test \amind~on an ARX dual-arm robot in real versions of the RMBench tasks Press and Cover (Fig.~\ref{fig:real}). Press requires the robot to count its presses, and Cover requires the robot to remember the color under each cup after the cups hide the blocks. We fine-tune the action
expert on 145 Press and 138 Cover teleoperated demonstrations.
Fast-WAM~\cite{yuan2026fast} is fine-tuned on the same demonstrations with the same number of training samples, and each method runs 20 trials per task from the same initial layouts. In our method, the agent reads the number on each card and counts each verified press. The agent writes the progress, the keyframe of the step that covered the next color and the region of the cup to lift into the native KV. Our method achieves success rates of 100\% on Press and 90\% on Cover, and Fast-WAM, which conditions only on the current observation, achieves 0\% and 10\%.

\begin{figure}[t]
\centering
\begin{minipage}[t]{0.485\textwidth}
\vspace{0pt}
\centering
    \includegraphics[width=\linewidth]{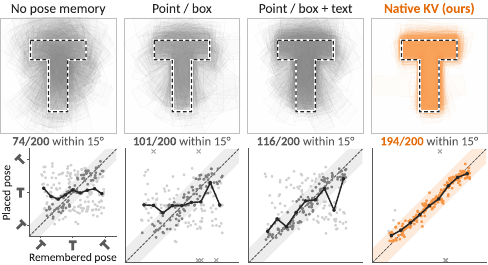}
\caption{\textbf{Memory forms on Swap T of RMBench~\cite{chen2026rmbench}.} Each column is one memory form.
The top row overlays the 200 placements on the remembered pose (dashed outline). The bottom row plots the placed orientation against the remembered one, with the $15^\circ$ tolerance band around the diagonal, the \textcolor{figgrey}{placements} \textcolor{figreg}{inside it}, the median line and crosses for placements
beyond the axis.}
\label{fig:evidence}
\end{minipage}\hfill
\begin{minipage}[t]{0.485\textwidth}
\vspace{0pt}
\centering
    \includegraphics[width=\linewidth]{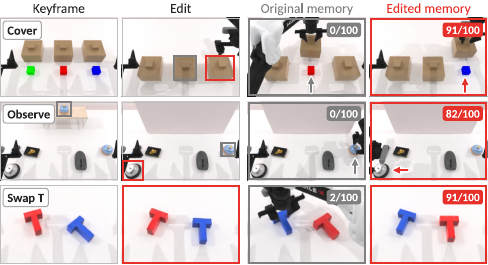}
\caption{\textbf{Memory intervention on three RMBench~\cite{chen2026rmbench} tasks.} Each row shows a past frame, the edit to
the keyframe or region, and the episode with the original (\textcolor{figgrey}{gray} border) and edited
(\textcolor{figred}{red} border) memory. The \textcolor{figgrey}{gray} and \textcolor{figred}{red} boxes mark the
original and edited targets, and the arrows mark the object that the robot acts on.
The numbers count the episodes that follow the edit.}

\label{fig:intervention}
\end{minipage}
\end{figure}

\subsection{Ablation Study}
\label{subsec:ablation}

We ablate the three parts of the working memory on Observe, Put Back and Swap T (Fig.~\ref{fig:ablation}). Each variant is fine-tuned on the same data with one or two parts removed. 

\mypara{Effect of the progress.}
The variant in Fig.~\ref{fig:ablation}(a) removes the progress. On Put Back, the button press leaves the scene unchanged, so neither the observation nor the keyframes show whether the press is done. The variant skips the press in most episodes. On Observe and Swap T, the success rates stay close to those of our method,
so the keyframes and regions specify every step of these tasks. The progress thus tells the action expert the current step.

\mypara{Effect of the keyframes.} 
The variant in Fig.~\ref{fig:ablation}(b) removes the goal frame on Put Back and Swap T and the context frames on Observe.
Without the goal frame, which shows the initial mat of the block on Put Back and the exact initial poses on Swap T, the action expert fails in most episodes of both tasks. On Observe, the regions mark the target, and the success rate barely changes. The keyframes thus carry the visual evidence of a past scene.

\mypara{Effect of the regions.}
The variant in Fig.~\ref{fig:ablation}(c) removes the regions. On Observe, where the regions mark the target that the agent identifies among objects, the action expert fails in most episodes. On Put Back and Swap T, the goal frame shows the past state, and the success rates barely change. The regions thus show which object a step acts on. Without keyframes and regions (Fig.~\ref{fig:ablation}(d)), the action expert fails in most episodes of the three tasks. The
past observations reach the action expert only through the keyframes and regions that the agent writes into the native KV.

\subsection{Further Analysis}
\label{subsec:analysis}

\mypara{Memory form.}
We compare different forms in which the memory reaches the action expert on Swap T, where the robot places each block at the initial pose of the other (Fig.~\ref{fig:evidence}). Three variants are fine-tuned on the same data and keep the progress. The first receives no memory of the initial poses, and the second receives the initial positions as boxes. The third receives the boxes and sentences that state the true initial position and orientation of each block in steps
of 1\,cm and $5^\circ$, encoded by the text encoder of the WAM in the same way as the instruction. With the native KV, our method places 194 of 200 blocks within the $15^\circ$ orientation tolerance of RMBench~\cite{chen2026rmbench}, and the placed orientation follows the remembered one over the whole range. The native KV thus preserves the visual evidence of the past in the form that the action expert reads.

\mypara{Memory intervention.}
We edit the keyframes or regions that the agent writes into the native KV and check whether the action expert follows the edit (Fig.~\ref{fig:intervention}). On Cover, the edit switches the keyframe and region to another cup, and the robot lifts that cup first in most episodes. On Observe, the edit moves the region to another object, and the robot lifts that object in most episodes. On Swap T, the edit replaces the goal frame with the first frame of another scene, and the robot places the blocks at the orientations in that frame in most episodes. With the original memory, paired episodes coincide before the edit, and the robot keeps the original targets. The action expert reads the keyframes and regions with its own attention, so the agent sets the target of each step by controlling the memory of the WAM.

\section{Conclusion}
\label{sec:conclusion}

We presented agentic KV memory control, in which a reasoning agent controls the memory of a WAM by writing into and manipulating its native KV, the action expert's KV cache. 
In \amind, the agent decides what to remember by grounding a task schema in each episode, and when to update its long-term memory by verifying whether a step has succeeded. The agent writes the progress as KV encoded from text, the keyframes as the WAM's own KV of past frames, and the regions as marks on the current frame's KV.
Our method achieves average success rates of 95.8\% on RMBench and 92.1\% on RoboTwin-MeM. 
Further analyses show that the action expert reproduces remembered poses when the memory is written into the native KV, and follows the edits made to the keyframes and regions.
By writing into the native KV, the agent connects its reasoning and prediction directly to the WAM's execution.

\FloatBarrier

\bibliographystyle{ieeenat_fullname}
\bibliography{main}

\newpage
\appendix
\renewcommand{\topfraction}{0.8}
\setcounter{figure}{0}
\setcounter{table}{0}
\renewcommand{\thefigure}{S\arabic{figure}}
\renewcommand{\thetable}{S\arabic{table}}
\renewcommand{\theHfigure}{supp.\arabic{figure}}
\renewcommand{\theHtable}{supp.\arabic{table}}
\section{Method Details}
\label{supp:method}

This section details the method of the main paper (Sec.~\ref{sec:method}). Sec.~\ref{supp:reason} covers the agentic memory
reasoning, Sec.~\ref{supp:write} the native KV writing, and Sec.~\ref{supp:train} training and inference.

\subsection{Agentic Memory Reasoning}
\label{supp:reason}

This subsection details the calls and the settings behind the agentic memory reasoning of Sec.~\ref{subsec:control}.
Each prompt box shows one call to the agent. At run time, every call reads the parts of the agent's long-term memory, the task state $\mathcal{H}_t$, that it needs, as text, and an image only when the call needs one, namely the first or the current frame.

\mypara{Agent model.}
The agent is Qwen3.8-27B~\cite{qwen38}, a vision-language model with 27B parameters that takes images and text as
input and answers in text. The agent is frozen and configured as in Sec.~\ref{subsec:impl}, and the same model
is used for all tasks, in simulation and on the real robot. Thinking is enabled for the induction of the task
schema, which takes place once per task before evaluation. At run time, thinking is disabled, and every answer is a
short JSON object. Disabling thinking keeps each call short, so that the agent can answer an event or name the keyframes between two action chunks and the robot rarely waits for it (Sec.~\ref{supp:time}).

\mypara{Task schema grounding.}
Both benchmarks annotate every demonstration with step-by-step descriptions. The agent reads these descriptions in a
compact form: each demonstration becomes a sequence of entries ``description x $k$'', where $k$ is the number of
consecutive annotated segments that carry the description, and identical sequences are listed once. From this input,
the agent writes the schema $\mathcal{S}$. For example, the demonstrations of Put Back reduce to four sequences that
differ in one word:

\begin{promptbox}{Schema induction (Put Back)}
\prole{Input}
[Instruction: write the sequence of steps that every episode of the task follows. A word that differs between
demonstrations at a step becomes a placeholder. A description with the same number of segments in every demonstration
is a step executed once, and a description whose numbers of segments are different multiples of one number is a step
with the count \{count\}. The answer gives the text and the count of every step, and marks with can\_end the steps
after which a demonstration ends.]

Pick up the block and move it to the center position. x 3 | Press the button. x 4 | Move the block back to the right
mat. x 3\\
Pick up the block and move it to the center position. x 3 | Press the button. x 4 | Move the block back to the back
mat. x 3\\
Pick up the block and move it to the center position. x 3 | Press the button. x 4 | Move the block back to the front
mat. x 3\\
Pick up the block and move it to the center position. x 3 | Press the button. x 4 | Move the block back to the left
mat. x 3

\prole{Agent}
\{"steps": [\{"text": "Pick up the block and move it to the center position.", "count": 1, "can\_end": false\},
\{"text": "Press the button.", "count": 1, "can\_end": false\},
\{"text": "Move the block back to the \{word\} mat.", "count": 1, "can\_end": true\}], "note": ""\}
\end{promptbox}

The count of a step is one, as for the three steps above, or \texttt{\{count\}}, which the agent reads from the
first frame of every episode, e.g., the digit on each of the two number cards in Press.
The schema is checked against the demonstrations: the descriptions of every demonstration have to match the steps of
the schema in order, with each placeholder standing for one or more words. When a demonstration does not match, the
agent receives the step of the mismatch as feedback and writes the schema again, at most twice.
Table~\ref{tab:schemas} lists the schemas of the RMBench tasks, which match all demonstrations, seven at the first
answer and two after one revision. In the table, each
\texttt{\{word\}} carries a name that indicates what the word is in the task, e.g., \texttt{\{direction\}} in Put
Back and \texttt{\{side\}} in Cover.

\begin{table*}[t]
\caption{\textbf{Task schemas induced by the agent on RMBench~\cite{chen2026rmbench}.} The step texts are the descriptions of the benchmark, and arrows separate the steps.
A placeholder in braces is grounded in each episode, and $\times$\,\texttt{\{count\}} marks a step with a repetition
count.}
\label{tab:schemas}
\centering
\footnotesize
\setlength{\tabcolsep}{3.8pt}
\begin{tabular*}{\textwidth}{@{}l@{\extracolsep{\fill}}p{0.875\textwidth}@{}}
\toprule
\multicolumn{1}{@{}c}{Task} & \multicolumn{1}{c@{}}{Schema} \\
\midrule
Observe & Wait for wall appear. $\rightarrow$ Pick up the target object. \\
Rearrange & Pick up the \texttt{\{side\}} block and move it to the \texttt{\{side\}} empty mat. $\rightarrow$ Press
  button. $\rightarrow$ Pick up the \texttt{\{side\}} block and move it between the two mats. \\
Put Back & Pick up the block and move it to the center position. $\rightarrow$ Press the button. $\rightarrow$ Move
  the block back to the \texttt{\{direction\}} mat. \\
Swap Blocks & Use \texttt{\{arm\}} arm to pick up the \texttt{\{block\}} block and move it to the \texttt{\{tray\}}
  tray. $\rightarrow$ Use right arm to pick up the \texttt{\{block\}} block and move it to the \texttt{\{tray\}} tray.
  $\rightarrow$ Use \texttt{\{arm\}} arm to pick up the \texttt{\{block\}} block and move it to the
  \texttt{\{tray\}} tray. $\rightarrow$ Use \texttt{\{arm\}} arm to pick up the \texttt{\{block\}} block and move it
  to the \texttt{\{tray\}} tray. $\rightarrow$ Press the button. \\
Swap T & Pick up both T-blocks with dual arms. $\rightarrow$ Move dual arms to original position. $\rightarrow$ Use
  the left arm to place the red T-block into the initial pose of the blue T-block. $\rightarrow$ Use the right arm to
  place the blue T-block into the initial pose of the red T-block. \\
Battery & Use dual arm to pick up the batteries and place them into the battery slots in the positive direction.
  $\rightarrow$ Pick up the left battery and place it into the battery slot in the negative direction. $\rightarrow$
  Pick up the right battery and place it into the battery slot in the negative direction. $\rightarrow$ Pick up the
  left battery and place it into the battery slot in the positive direction. \\
Ranking & Press the button. $\rightarrow$ Swap the middle block and the right block. $\rightarrow$ Press the button.
  $\rightarrow$ Swap the left block and the right block. $\rightarrow$ Press the button. $\rightarrow$ Swap the left
  block and the middle block. $\rightarrow$ Press the button. $\rightarrow$ Swap the middle block and the right block.
  $\rightarrow$ Press the button. $\rightarrow$ Swap the left block and the right block. $\rightarrow$ Press the
  button. \\
Cover & Cover the left block with the left cover. $\rightarrow$ Cover the middle block with the middle cover.
  $\rightarrow$ Cover the right block with the right cover. $\rightarrow$ Open the \texttt{\{side\}} cover to uncover
  the blocks in the order of red, green, and blue. $\rightarrow$ Open the \texttt{\{side\}} cover to uncover the
  blocks in the order of red, green, and blue. $\rightarrow$ Open the \texttt{\{side\}} cover to uncover the blocks in
  the order of red, green, and blue. \\
Press & Press the left button one time. $\times$\,\texttt{\{count\}} $\rightarrow$ Press the middle button one time.
  $\times$\,\texttt{\{count\}} $\rightarrow$ Press the confirm button. \\
\bottomrule
\end{tabular*}
\end{table*}

\mypara{Referent grounding.}
The agent grounds each referent in one of two ways. When a referent is a fixed place of the task layout, the agent answers a question about the scene. For example, in Cover, the agent reads the color at each place in the first frame, before the covers hide the blocks. When a referent
is an object in the head view, the agent chooses among numbered objects in a frame. For example, in Observe, the agent
receives the head view with a numbered box around each object on the table and answers with the number of the object
that matches the object on the shelf. The boxes come from the difference between the head view and a background image
of the table, with no object labels or poses. The prompt box below shows one call of each kind.

\begin{promptbox}{Referent grounding}
\prole{Input (Cover)}
[first head-view frame] Three colored blocks lie in a row in front of three covers. Which block color is at each
place? Answer as JSON: \{"left": color, "middle": color, "right": color\}

\prole{Agent}
\{"left": "green", "middle": "red", "right": "blue"\}

\prole{Input (Observe)}
[shelf object, enlarged] [head view after the wall appears, with numbered boxes] [each numbered object, enlarged]
Exactly one of the numbered objects on the table is the same object as the one on the shelf, with the same type and
the same appearance. Answer as JSON: \{"shelf": short description, "choice": number\}

\prole{Agent}
\{"shelf": "blue dome with wooden base and knob", "choice": 5\}
\end{promptbox}

The simulator records the correct answers for ten tasks, each with 100 evaluation episodes: Cover, Observe, Press,
Swap Blocks, Rearrange and Swap T of RMBench, and Press Keyframe, Pick Unhidden, Pick in Order and Find Seal of
RoboTwin-MeM~\cite{yang2026eventvla}.
In 996 of these 1000 episodes, all answers that the agent returns are correct.

\mypara{Task state update.}
At an event of step $k$, the agent receives the task state $\mathcal{H}_t$ as a table and answers \texttt{COMMIT} or \texttt{REJECT}.
The table lists every step of the grounded schema with its committed count $c_k$, marks the
current step, and states
for every step what a wrong \texttt{COMMIT} and a wrong \texttt{REJECT} cost: fatal when the task no longer succeeds,
repairable when a later check reveals the error, and harmless otherwise. The last lines give the event: the step
whose effect the detector reports, the time step and the detector's probability, followed by the agent's own checks
of this step, if any.

\begin{promptbox}{Answering an event (Cover)}
\prole{Input}
step 1: "Cover the left block with the left cover." -{}- done 0 of 1; wrong COMMIT: fatal, wrong REJECT: harmless
[current step]\\
step 2: "Cover the middle block with the middle cover." -{}- done 0 of 1; wrong COMMIT: fatal, wrong REJECT:
harmless\\
{}[the remaining steps]\\
Event: the detector reports the effect of step 1 at time step 119, probability 1.000.\\
Answer \{"action": "COMMIT"\} to count the event, or \{"action": "REJECT"\}.

\prole{Agent}
\{"action": "COMMIT"\}
\end{promptbox}

In its own check, the agent answers with \texttt{TRUE}, \texttt{FALSE} or \texttt{UNKNOWN} whether the current frame
shows the effect of the step. For example, the question for the first step of Put Back is whether the block lies at
the center position. The agent checks the current frame when, within the current step, a gripper has closed, the
robot has come back to rest and no event of the step is reported. A confirming answer raises an event, which the
agent answers as above, and an event of a completed step leaves the task state unchanged. The agent hands step
$k{+}1$ to the action expert when the robot's state shows that the robot
is at rest: the joints are still, and the grippers and arms have reached the state in which step $k$ ends, e.g., an
open gripper or an arm back at its initial pose.

\mypara{Event detectors.}
A step takes effect at one moment of the robot's motion, e.g., when a button goes down or a grasp holds. This
moment shows in the robot's trajectory and in the observation at this time step. Afterwards, the step may leave an
outcome in the scene, e.g., a block on its mat, and some steps leave none: a button press leaves the scene
unchanged. The agent is frozen and has not seen how the attempts of the WAM succeed or fail. In simulation, each task
therefore has a detector, which learns this difference from rollouts of the WAM and reports the moment of each effect as an
event.

The detector has one output per step effect of the schema. At every time step, the detector reads the
robot's trajectory over the last 16 time steps, 28 values per time step (the pose of both end effectors and the 14
joint and gripper positions), and $\mathrm{KV}(o_t)$ of the 11th layer, which is encoded every four time steps: its
keys and values are averaged over the 120 tokens and reduced to 32 dimensions by principal component analysis. The
multilayer perceptron of Sec.~\ref{subsec:impl} maps this input to the probability that each effect took place within
the last four time steps. The detector reports an event when a probability exceeds 0.5 and the previous event of the
same effect lies more than a minimum interval back. The threshold is the same for every task, and the interval is
derived from the training rollouts.

The detector is trained on rollouts, i.e., episodes that the fine-tuned WAM executes in development scenes
(Sec.~\ref{subsec:finetune}). About one fifth of the scenes are held out to calibrate the probability that the agent
receives. The labels are the time steps at which the simulator records each effect. The
simulator provides labels in training alone: at test time, the detector reads the robot's state and
$\mathrm{KV}(o_t)$. Table~\ref{tab:settings} lists the training settings. At times, a step takes effect and the detector reports no event or a late one.
In Ranking, the detector misses the second swap of the middle and right blocks in about half of the episodes that contain it, since its probability for this step stays close to the threshold, with a median of 0.62 where the step is reported.
When such a step leaves an outcome, the agent's own check reads it from the current frame. The two sources of events
thus cover each other: the detector registers the steps that leave no outcome, and the
agent's check registers the outcomes whose moment the detector misses.

\mypara{Working memory composition.}
The progress $\mathcal{P}_t$ and the regions $\mathcal{R}_t$ follow from the task state without a further call
(Sec.~\ref{supp:write}). For the keyframes $\mathcal{T}_t$, the agent reads its committed steps with their recorded
time steps, as text, and names the time step of each keyframe:

\begin{promptbox}{Naming the keyframes (Swap T)}
\prole{Input}
[task instruction]\\
Committed steps: step 1, completed at time step 85; step 2, completed at time step 123.\\
Current step: step 3, "Use the left arm to place the red T-block into the initial pose of the blue T-block."\\
Current time step: 192.\\
Name a past frame for each role.\\
GOAL: the earliest frame that shows a state from the start of the episode which the current step has to reproduce and
which is no longer visible; otherwise null.\\
ANCHOR: the frame at which the manipulated object was last picked up or put down (the latest moment its grasp or its
position was set); before any pick-up or put-down, the
frame at which the current step started.\\
RECENT: the frame one action chunk ago.\\
Answer as JSON: \{"goal": time step or null, "anchor": time step or null, "recent": time step or null\}

\prole{Agent}
\{"goal": 0, "anchor": 123, "recent": 168\}
\end{promptbox}

\texttt{GOAL} is the goal frame, and \texttt{ANCHOR} and \texttt{RECENT} are the two context frames of
Sec.~\ref{subsec:control}. In the call above, the first frame shows the initial pose of the blue T-block.
The agent records in the task state the time steps at which a gripper closes and at which each step is completed. In a step of
Cover that opens a cover, the goal frame shows the block of the requested color when the gripper closes on its cover in the covering step. In this frame, the gripper holds the cover in front of the block that the cover hides afterwards. The agent selects this frame from the grounded color and
these records.

\subsection{Native KV Writing}
\label{supp:write}

\begin{figure}[t]
\centering
\includegraphics[width=0.6\linewidth]{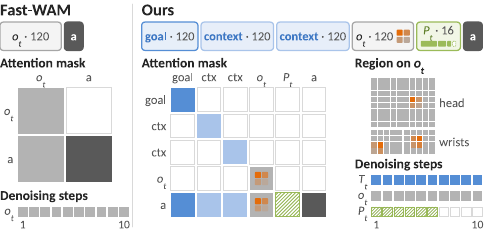}
\caption{\textbf{One layer of the native KV.} Left: Fast-WAM~\cite{yuan2026fast}. Right: our method. Top: the token groups with their sizes. Each keyframe is placed at its temporal position $\tau-t$ and carries its
role embedding, the squares on the current frame mark a region, and the progress holds its three fields and two
padding tokens (dashed). Middle: the attention masks, with queries as rows and keys as columns. Right of the mask:
the 120 tokens of the current frame, the head view above the two wrist views, shaded by their region weights $w_i$.
Bottom: the denoising
steps at which each group is read. The progress is read in the first 6 of the 10 steps (hatched).}
\label{fig:kvlayer}
\end{figure}

This subsection details the native KV writing of Sec.~\ref{subsec:write}: what the native KV holds in one layer, and
how the agent writes each
part of the working memory. Fig.~\ref{fig:kvlayer} gives an overview of one layer of the native KV.

\mypara{Composition of the native KV.}
In each of the 30 layers, the action expert projects its tokens to the same 24 attention heads of 128 dimensions as
the video expert, so every key and every value has 3072 dimensions and the queries of the action tokens read the
keys of the video expert directly. In the $384\times320$ frame (height $\times$ width), the head view takes $256\times320$ pixels on top and the two
wrist views $128\times160$ pixels each below. Each camera image has $240\times320$ pixels and is resized to its part
of the frame. The 120 tokens of a frame form a grid of $12\times10$ patches of
$32\times32$ pixels: 80 tokens for the head view and 20 for each wrist view.
In every layer, the native KV $\mathcal{C}_t$ holds three groups of keys and values: the 120 tokens of the current
frame, 120 tokens for each of at most three keyframes, and 16 tokens of the progress, namely the 8, 4 and 2 tokens
of the three fields and 2 padding tokens with constant content. A layer thus holds at most
$120+3\times120+16=496$ tokens, compared with 120 in Fast-WAM, and this bound does not grow with the episode length. A keyframe that the current step does not need is left out. At the first chunk of an episode, no past
frame exists, so $\mathcal{T}_0$ is empty, and the keyframes are written from the second chunk on.

The attention mask extends that of Fast-WAM: every keyframe attends to itself alone, as the current frame does, the
progress has no queries, since its keys and values are written directly, and the 32 action tokens of the chunk
attend to all three groups. No additional layer or attention module is added to the action expert.

\mypara{Writing the progress.}
Each field of $\mathcal{P}_t$ is one line of text. After the first step of the Cover episode of Sec.~\ref{supp:reason},
\texttt{<NOW>} is the line \textit{NOW: Cover the middle block with the middle cover.}, \texttt{<FACT>} is the line
\textit{DONE: Cover the left block with the left cover.}, and \texttt{<ATTEMPT>} states that the step is in
execution. The agent's vision-language model reads
the line alone, with thinking disabled, and the feature vector of the field concatenates the hidden states of the last token
at four of its layers, the 16th, 32nd, 48th and 64th.
With 5120 dimensions per layer, the vector has 20{,}480 dimensions.
The fixed transform of Sec.~\ref{subsec:write} maps this vector to keys and values,
separately for every field, every layer of the WAM, and the keys and the values.
(1)~The vector is padded with zeros to $2^{15}$ dimensions and multiplied by a random orthogonal matrix, the product
of a random permutation, random signs and the Walsh-Hadamard matrix.
(2)~The result is cut into blocks of 127 coordinates, one block for each attention head of each token. A field of
$n$ tokens uses the first $24n$ blocks, so every token of a field receives different coordinates of the vector of
this field.
(3)~Each block is extended by a constant coordinate, normalized to unit length, reflected so that this
coordinate points along the mean direction of the WAM's own keys, or values, of this layer and head, and scaled to
their mean norm, both measured on frames of the demonstrations.
The permutation and the signs are drawn once from a fixed seed, and the transform has no trained parameter. The
progress has no temporal position, so its keys are not rotated. The lines of a task form a finite set, so their keys and
values are computed before deployment, and the agent is not called for the progress at run time.

\mypara{Writing the keyframes.}
The video expert encodes a keyframe $o_\tau$ as a single frame at temporal position 0, together with the
instruction and the robot's joint positions at time step $\tau$, like the current
frame. The agent places the keyframe at its time of observation by rotating the keys. The rotary position embedding of
the WAM assigns a band of coordinates in every head to the temporal position and counts this position in latent
frames, one of which spans 16 time steps. The temporal position $\tau-t$ of Eq.~\eqref{eq:keyframe} thus corresponds
to $\delta=(\tau-t)/16$ latent frames, a fractional value, and each pair of coordinates in the band is rotated by the
angle $\delta\,\theta_j$, where $\theta_j$ is the frequency of the pair. The position is not clipped, so a keyframe
from the start of a long episode keeps its temporal distance to the current frame. The rotated keys are read by the
action expert alone, which is fine-tuned with these positions, while the frozen video expert encodes every frame at
position 0. The rotation leaves the spatial bands and the values unchanged, so the keyframe
keeps the spatial layout of its tokens.
The role embedding $E_\rho$ in Eq.~\eqref{eq:keyframe} is added to all 120 tokens after the
rotation. The goal frame uses $E_{\mathrm{goal}}$, and the two context frames share $E_{\mathrm{context}}$.

\mypara{Writing the regions.}
A region is a square around the projection of the referent's position, a point on the table that is fixed once the
agent has grounded the referent (Sec.~\ref{subsec:write}).
The projection uses the calibration of the cameras: the head camera is static, and each wrist camera is rigidly
mounted on its arm, so its pose follows from the joint positions.
The half-width is set once to about the size of the referent, 3 to 5\,cm on the table, so the square
is about one image patch wide in the head view. In a wrist view, the half-width is converted to pixels with the
depth of the referent and the focal length of the wrist camera.
The weight $w_i$ in Eq.~\eqref{eq:region} is computed per view. A view in which the projection falls outside the
image has zero weights, and in a step without a referent, all weights are zero and
$\mathrm{KV}(o_t;\mathcal{R}_t)=\mathrm{KV}(o_t)$. All views and all referents share $E_{\mathrm{region}}$, so the
weights $w_i$ alone determine which tokens of the current frame are marked.

\subsection{Training and Inference}
\label{supp:train}

This subsection details the training and inference of Sec.~\ref{subsec:finetune}: how a demonstration becomes training
samples for the action expert, and how the agent and the WAM interact in the closed loop. Table~\ref{tab:settings}
lists the numerical settings.

\mypara{Fine-tuning.}
Fine-tuning starts from the released Fast-WAM checkpoint. A training sample consists of the frame $o_t$ at a time step $t$ of a demonstration, a working memory $M_t$ and a
target chunk of 32 actions. The language annotation of a demonstration assigns each step description to a span of
time steps. For a time step $t$ in the span of step $k$, the task state has the steps before $k$ completed, and the
progress $\mathcal{P}_t$ is rendered from this state. Every repetition of a step has its own span and is treated as a step of its own. For the keyframes $\mathcal{T}_t$, the agent answers the naming
call of Sec.~\ref{supp:reason} every 8 time steps and at the start of every step of every training episode. The call
receives the completed steps and their time steps from the annotation, and a sample at time step $t$ uses the
keyframes of the latest answer. The regions $\mathcal{R}_t$ lie around the demonstration's referents.

The target chunk holds the 32 actions of the demonstration from $t$ on. When step $k$ ends within the chunk, the
actions after its end repeat the last action of the step, so the action expert learns to complete the step that the
progress names and to hold its final pose until the progress names step $k{+}1$. The progress is present in the
samples with a noise level $\sigma\ge0.45$, which correspond to the first 6 of the 10 denoising steps at inference.

\begin{algorithm}[t]
\caption{Closed-loop inference for one episode}
\label{alg:inference}
\small
\renewcommand{\algorithmicrequire}{\textbf{Input:}}
\begin{algorithmic}[1]
\Require instruction $l$, task schema $\mathcal{S}$, agent, detector, policy $\pi$
\State read the counts $n_k$ from $o_0$;\quad $k\gets1$;\quad $c_j\gets0\ \ \forall j$;\quad $t\gets0$
\While{the episode has not ended}
  \State $M_t\gets f_{\mathrm{reason}}(\mathcal{H}_t,\,o_t,\,l)$ \Comment{Sec.~\ref{supp:reason}}
  \State $\mathcal{C}_t\gets f_{\mathrm{write}}(M_t,\,o_{\le t})$ \Comment{Sec.~\ref{supp:write}}
  \State $(a_1,\dots,a_{32})\sim\pi(\,\cdot\mid\mathcal{C}_t,\,l)$ \Comment{10 denoising steps}
  \For{$i=1,\dots,24$}
    \State execute $a_i$;\quad observe $o_{t+1}$;\quad $t\gets t+1$
    \If{an event of step $k$ is reported}
      \State agent answers $y$;\quad $c_k\gets c_k+\mathds{1}(y=\texttt{COMMIT})$
    \EndIf
    \If{$c_k=n_k$ \textbf{and} the robot is at rest}
      \State $k\gets k+1$;\quad \textbf{break} \Comment{hand-over}
    \EndIf
  \EndFor
\EndWhile
\end{algorithmic}
\end{algorithm}

\mypara{Closed-loop inference.}
Algorithm~\ref{alg:inference} summarizes one episode, where $n_k$ is the repetition count of step $k$ and the task state $\mathcal{H}_t$ holds the current step $k$, the counts $c_j$, the referents and the recorded time steps. At test time, our method reads the instruction, the RGB images
of the head and wrist cameras and the robot's own state, which comprises the joint positions, the gripper openings
and the poses of the end effectors. When the agent hands over step $k{+}1$, the robot ends the current chunk without executing its remaining actions, and the
action expert denoises a new chunk for step $k{+}1$ from the updated native KV (line 11). Sec.~\ref{supp:time} reports the inference
time.

\begin{table}[h]
\caption{\textbf{Training and inference settings.} $^\dagger$We scale this rate by the mean absolute value of the
current frame's keys and values.}
\label{tab:settings}
\centering
\resizebox{0.5\linewidth}{!}{%
\begin{tabular}{ll}
\toprule
Setting & Value \\
\midrule
\rowcolor{sectiongray}
\multicolumn{2}{c}{\textit{Fine-tuning}} \\
\midrule
Optimizer & AdamW, weight decay 0.01 \\
Learning rate & $10^{-4}$, cosine decay to $10^{-5}$ \\
Warmup & linear, up to 500 updates \\
Gradient clipping & norm 1.0 \\
Samples per update & up to 64 \\
Updates & 36k to 66k, by task \\
Weight averaging & EMA, decay 0.999, every 20 updates \\
Evaluated checkpoint & last EMA checkpoint \\
Optimizer of $E_{\mathrm{region}}$ & Adam, learning rate 0.02$^\dagger$ \\
Noise level $\sigma$ & distribution of Fast-WAM~\cite{yuan2026fast} \\
$\sigma$ from the 10 inference levels & with probability 0.5 \\
Loss weight over $\sigma$ & at least 0.25 of its peak \\
Progress & read at $\sigma\ge0.45$ \\
\midrule
\rowcolor{sectiongray}
\multicolumn{2}{c}{\textit{Detector}} \\
\midrule
Network & MLP, widths 128 and 64, dropout 0.1 \\
Optimizer & Adam, weight decay $10^{-4}$ \\
Learning rate & $10^{-3}$ \\
Batch size, epochs & 512, 40 \\
Event threshold & 0.5 \\
\midrule
\rowcolor{sectiongray}
\multicolumn{2}{c}{\textit{Inference}} \\
\midrule
Action chunk & 32 actions, the first 24 executed \\
Denoising steps & 10, the progress read in the first 6 \\
Agent & greedy decoding, thinking disabled \\
\bottomrule
\end{tabular}}
\end{table}

\section{Experimental Setup}
\label{supp:setup}

\subsection{Training and Inference Settings}
\label{supp:finetune}

Table~\ref{tab:settings} lists the settings of fine-tuning, of the detectors and of inference.

\mypara{Sources of the results.}
Each row of Table~\ref{tab:rmbench} is taken from the paper of the method, except MemER, reported by
RMBench~\cite{chen2026rmbench}, Fast-WAM and LingBot-VA, reported by MemoryWAM~\cite{yang2026memorywam}, and
MemoryVLA, reported by EventVLA~\cite{yang2026eventvla}.
Where a paper reports several variants of its method, Table~\ref{tab:rmbench} takes AR-WAM with the Qwen3.8-27B
agent, IMPRINT in its recurrent variant, and EventVLA in its configuration with visual anchors, for which it reports
per-task results. All other rows of Table~\ref{tab:robotwin_mem} are taken from EventVLA~\cite{yang2026eventvla}, which
introduces RoboTwin-MeM and lists StarVLA-OFT as QwenOFT.

\mypara{Our method.}
Besides the demonstrations and their step-by-step descriptions, the training of our method uses the scripted episodes
and, for the detector, the step effects that the simulator records in the development rollouts
(Sec.~\ref{supp:reason}). At test time, our method reads the instruction, the camera images and the robot's state.

\section{Real-World Experiments}
\label{supp:real}

This section details the real-world experiments of Sec.~\ref{subsec:real}.

\subsection{Platform and Data}
\label{supp:realdata}

\begin{figure}[t]
\centering
\definecolor{figred}{HTML}{E8302A}
\includegraphics[width=0.5\linewidth]{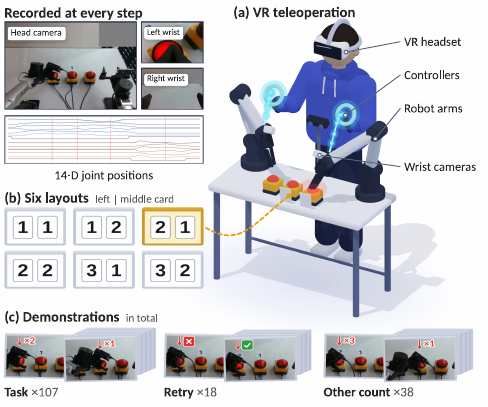}
\caption{\textbf{Data collection on the robot, shown for Press.} (a)~An operator wears a VR headset and guides each arm with one controller (glowing lines). The robot faces the viewer, so its left arm is on the right. The screens at the top left show what is recorded at every step: the three camera views and the 14-D joint positions of one demonstration, with its presses marked. (b)~The six layouts of the left and the middle card, with the layout of (c) highlighted. (c)~Each layout is recorded with three kinds of demonstrations, shown by real frames: the task itself, a retry after a failed press, and another count of presses in the same layout. Each number counts the demonstrations of its kind. The \textcolor{figred}{arrows} mark the presses with their counts, and the cross and the tick mark the failed press and the retry. The operator and the robot are illustrated.}
\label{fig:realdata}
\end{figure}

The robot is an ARX dual-arm robot with six joints and a parallel gripper per arm. As in RMBench, a state and an
action have 14 dimensions, and an action sets the joint positions and gripper openings. Three Intel RealSense
cameras, one on the head and one on each wrist, record at $1280\times720$ pixels and 30\,Hz. Each image is cropped to 4:3 and
resized to $320\times240$ pixels, the three views are tiled into one frame as in simulation
(Sec.~\ref{supp:write}), and the recordings are subsampled to 15\,Hz.
The demonstrations are collected by VR teleoperation: an operator with two controllers guides both
arms. Fig.~\ref{fig:realdata} shows the collection for Press, and Cover is recorded the same way. We record 163
demonstrations for
Press and 156 for Cover, use
145 and 138 for fine-tuning, and hold out 18 per task for validation. Press has six layouts, with a number from one to
three on the left card and one or two on the middle card, and Cover has the six orders of the three colors. Some
demonstrations show a retry after a failed press or grasp (18 per task), and some show another count or order of
lifting in the same layout (38 for Press and 30 for Cover), so that the memory alone determines the action. Fast-WAM is fine-tuned on the same
data.

\subsection{The Agent on the Robot}
\label{supp:realagent}

The agent grounds each episode in the first head frame: it reads the numbers on the two cards in Press, and the colors
of the three blocks in Cover, from which the order of lifting follows. In Cover, the agent names the keyframes for
every chunk as in Sec.~\ref{supp:reason}, and the region lies in the head view on the block under the cup to lift,
which is located in the first frame by its color. In both tasks, the effect of a step shows directly in the observations of the robot, so no detector is trained. In
Press, an event is the LED of a button that lights up in the camera images after at least five time steps off. In Cover, an event is a gripper that
closes, moves by at least 8\,cm and opens again. Each event is counted in the task state, and the
progress names one press or one lift at a time.

\subsection{Evaluation Protocol}
\label{supp:realprotocol}

Each method runs 20 trials per task from a fixed list of initial layouts, in which every layout appears
three or four times, and the operator sets up each trial anew. A Press trial succeeds when the confirm
button is pressed after the left and the middle button have been pressed as many times as their cards state, where
each event of Sec.~\ref{supp:realagent} counts as one press. A Cover trial
succeeds when the three blocks are covered, the cups are lifted in the order red, green and blue and returned to their
places, and no cup or block is knocked over. A trial ends after 180 seconds at the latest.

\section{Inference Time}
\label{supp:time}

\begin{figure}[t]
\centering
\definecolor{figorange}{HTML}{E46C0A}
\definecolor{figdgrey}{HTML}{595959}
\includegraphics[width=0.6\linewidth]{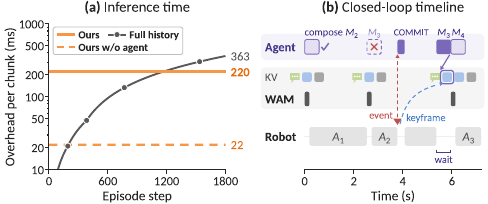}
\caption{\textbf{Inference time along an episode and in the closed loop.} (a)~Overhead per action chunk over
Fast-WAM~\cite{yuan2026fast} against the episode step, on a log scale. The \textcolor{figreg}{solid line} is our
method, averaged over the nine RMBench~\cite{chen2026rmbench} tasks, the \textcolor{figreg}{dashed line} omits the
wait for the agent, and the \textcolor{figdgrey}{line with markers} keeps the full history, likewise without the wait for the agent,
measured at the marked episode lengths. (b)~Timeline of the agent, the WAM and the robot over three action chunks, with an event in the
second. Bar lengths are the mean durations measured in simulation.}
\label{fig:latency}
\end{figure}

We measure the inference time that our method adds to Fast-WAM~\cite{yuan2026fast} per chunk
(Fig.~\ref{fig:latency}(a)). In the WAM, the working memory adds 22\,ms to the 165\,ms of Fast-WAM. The agent writes only the progress, the
regions and at most three keyframes, so the KV cache stays bounded and this overhead is independent of the episode
length. A full-history variant keeps one frame per past chunk in the native KV, and its overhead grows with the
episode length. The agent runs asynchronously with the robot (Fig.~\ref{fig:latency}(b)). The task state changes only
at events, so the agent composes the working memory of the next chunk while the robot executes the current chunk. The
robot thus starts most chunks without waiting. At an event, the robot waits while the agent answers it and composes
the working memory again. With these waits, our overhead averages 220\,ms per chunk.

\end{document}